\documentclass{article}
\usepackage{PRIMEarxiv}
\usepackage[utf8]{inputenc}
\usepackage[T1]{fontenc}
\usepackage{amsmath,amssymb}
\usepackage{graphicx,booktabs,array,setspace}
\usepackage{microtype}
\usepackage[font=small,labelfont=bf]{caption}
\usepackage[hidelinks]{hyperref}
\hypersetup{
  pdftitle={dMRI-Agent: An LLM-Driven Intelligent Agent for Automating Computational Diffusion MRI Workflows},
  pdfauthor={Wei Zhang, Chengjin Li, Guanlin Huang, Yui Lo, Ye Wu, Li Yin, Yuqian Chen, Fan Zhang},
  pdfkeywords={diffusion MRI, intelligent agents}
}
\title{\fontsize{15.8}{19}\selectfont \textnormal{dMRI-Agent}: An LLM-Driven Intelligent Agent\\for Automating Computational Diffusion MRI Workflows}
\author{
  \large Wei Zhang\textsuperscript{1},\quad Chengjin Li\textsuperscript{1},\quad Guanlin Huang\textsuperscript{1},\quad Yui Lo\textsuperscript{2},\\[3pt]
  \large\bfseries Ye Wu\textsuperscript{3},\quad Li Yin\textsuperscript{4},\quad Yuqian Chen\textsuperscript{5},\quad Fan Zhang\textsuperscript{1,*}\\[8pt]
  \normalfont\small \textsuperscript{1}University of Electronic Science and Technology of China, Chengdu, China\\
  \normalfont\small \textsuperscript{2}Baidu AI Cloud, Beijing, China\\
  \normalfont\small \textsuperscript{3}Nanjing University of Science and Technology, Nanjing, China\\
  \normalfont\small \textsuperscript{4}West China Hospital, Sichuan University, Chengdu, China\\
  \normalfont\small \textsuperscript{5}Tianjin University, Tianjin, China\\[5pt]
  \normalfont\small \textsuperscript{*}Correspondence: \href{mailto:zhangfanmark@gmail.com}{zhangfanmark@gmail.com}
}

\begin{document}
\maketitle
\vspace{-1.2em}

\begin{abstract}
Diffusion MRI (dMRI) is essential for characterizing white-matter connectivity and brain tissue microstructure, supporting a wide range of neuroscientific and clinical investigations. However, dMRI analysis involves complex computational workflows spanning data preprocessing, tissue modeling, connectivity analysis, and result interpretation, whose execution requires substantial domain expertise and coordination across heterogeneous software tools. Here, we introduce dMRI-Agent, a large language model (LLM)-driven intelligent agent system that automates dMRI processing and analysis through natural-language instructions. dMRI-Agent incorporates an expert-guided protocol design that integrates domain-specific knowledge and established analysis practices to guide and constrain agent decision-making. Further, dMRI-Agent adopts an adaptive Planner--Executor architecture that separates global workflow planning from stage-level execution, mitigating contextual burden and improving computational efficiency. Integrated into 3D Slicer, dMRI-Agent provides an accessible interface for user interaction, data management, and result visualization, leveraging an established neuroimaging platform and its broader user and developer ecosystem. Evaluations across heterogeneous datasets and benchmark dMRI workflows demonstrate that dMRI-Agent reproduces manually generated reference outputs while incurring substantially lower computational costs than representative general-purpose agents. Together, these findings establish the potential of intelligent agents to enable reliable, efficient, and extensible automation of complex dMRI analysis, lowering the barrier to conducting reproducible neuroimaging research. Code and usage instructions are available at \url{https://github.com/NeuroDMRI/dMRI-Agent}.
\end{abstract}

\section{Introduction}

Diffusion MRI (dMRI)~\cite{ppQ8ekW} is an advanced imaging technique that can non-invasively characterize tissue microstructure~\cite{ppucwOk} and structural connectivity~\cite{ppPgVKB} within the brain. It has played an important role in investigating brain development and aging across the lifespan~\cite{ppG1dxv,ppTV2ZJ}, neurodegenerative diseases~\cite{ppmd8Ch}, and planning neurosurgical interventions~\cite{ppbQlag}. However, complex computational workflows remain a well-known challenge in dMRI analysis. Typical dMRI workflows include data preprocessing (e.g., data conversion, artifact correction, registration and segmentation)~\cite{ppOhjxJ}, tissue modeling (e.g., biophysical model fitting and fiber orientation estimation)~\cite{ppXVmZw}, connectivity analysis (e.g., tractography and connectomics)~\cite{ppXydLr}, and result interpretation (e.g., visualization and group difference analysis)~\cite{pp3nwMF}. In practice, these steps rely on multiple software tools or packages, which often differ in user interfaces, input/output conventions, file organization, parameter naming, dependencies, and other implementation details~\cite{ppSW263,ppF2z90,ppp2WkA}. This heterogeneity poses a substantial barrier to developing integrated pipelines for flexible, executable, reproducible, and interpretable dMRI analysis, placing a heavy burden on users. Effective use therefore requires strong expertise in and hands-on experience with a diverse range of dMRI algorithms and software tools. An ideal dMRI processing and analysis system should accommodate users across diverse backgrounds (e.g., clinicians, neuroscientists, engineers, and algorithm developers), allow them to express their objectives---preferably in natural language---and then automate the underlying computational tasks while adhering to well-established methods and expert workflows.

In recent years, large language models (LLMs) have made substantial progress, enabling not only open-ended text generation and few-shot generalization but also complex multi-step problem-solving~\cite{ppuYLSz,ppmv4H5,ppjVkrK}. Building on these advances, LLM-based agents integrate language reasoning with external actions, allowing models to generate plans, invoke software tools, interpret execution feedback, and iteratively refine decisions based on task goals and environmental states~\cite{pptvu9u,ppzZgM0,ppWas2b,ppPi0bb}. Such agent-based workflows have been successfully used in engineering design~\cite{ppDFjmP}, autonomous chemical research~\cite{pptWnR7}, clinical diagnosis~\cite{pp0bZcr}, and medical imaging analysis~\cite{pphlXYu}, where agents coordinate knowledge acquisition, reasoning, tool execution, decision-making, and verification. These advances position LLM agents as interactive controllers for orchestrating complex computational and scientific workflows, opening new possibilities for automating dMRI processing and analysis.

The unique demands of dMRI computation, however, restrict the direct applicability of general-purpose agents, motivating the need for a domain-specific design. First, dMRI analysis relies on heterogeneous software ecosystems with differing algorithms, interfaces, versions, runtime environments, and package dependencies~\cite{ppMQiNc}. Reliable automation therefore requires not only invoking individual programs but also resolving dependencies, passing data and parameters across stages, monitoring execution, handling failures, and verifying outputs. Predefined tool interfaces offer explicit control but become difficult to maintain as workflows and software evolve, whereas dynamic code- or command-based execution is more flexible but demands reliable execution and verification~\cite{ppSeRXz}. Second, dMRI requires substantial domain knowledge for method selection, parameter configuration, stage dependencies, and quality control~\cite{ppZHuad,ppkosIz}. Although tailored medical imaging agents have been developed to improve controllability in specialized applications, existing approaches are often designed around particular data characteristics, predefined processing objectives, or specific downstream analyses~\cite{ppEHquN,ppEik6v}. Third, dMRI workflows vary widely in length and complexity, from short single-stage pipelines to long multi-stage ones involving repeated quality assessment, branching, and downstream analyses. This imposes different demands on planning and state management: short workflows need limited context, whereas long ones require sustained state tracking, quality-control monitoring, and reliable stage-transition decisions. As context accumulates, however, irrelevant history can dilute attention and increase decision errors~\cite{pp7va3k,ppq31iy}. To solve this problem, related work separates planning from execution with multi-agent or multi-role design to isolate task-specific context and keep individual roles focused on their assigned responsibilities. However, overly fine task decomposition and frequent handoffs may require repeated context transfer, offsetting the context-saving benefit of role separation~\cite{pp0bZcr,pphlXYu,ppNAZ5L}. Together, these motivate a domain-specific dMRI agent that can incorporate explicit domain knowledge, separate planning from execution while adjusting task-delegation granularity to balance context isolation and handoff overhead across workflows of varying length and complexity, and robustly orchestrate heterogeneous neuroimaging software while maintaining reliable state tracking and quality control throughout the workflow.

\begin{figure}[htbp]\centering
\includegraphics[width=\linewidth,height=0.65\textheight,keepaspectratio]{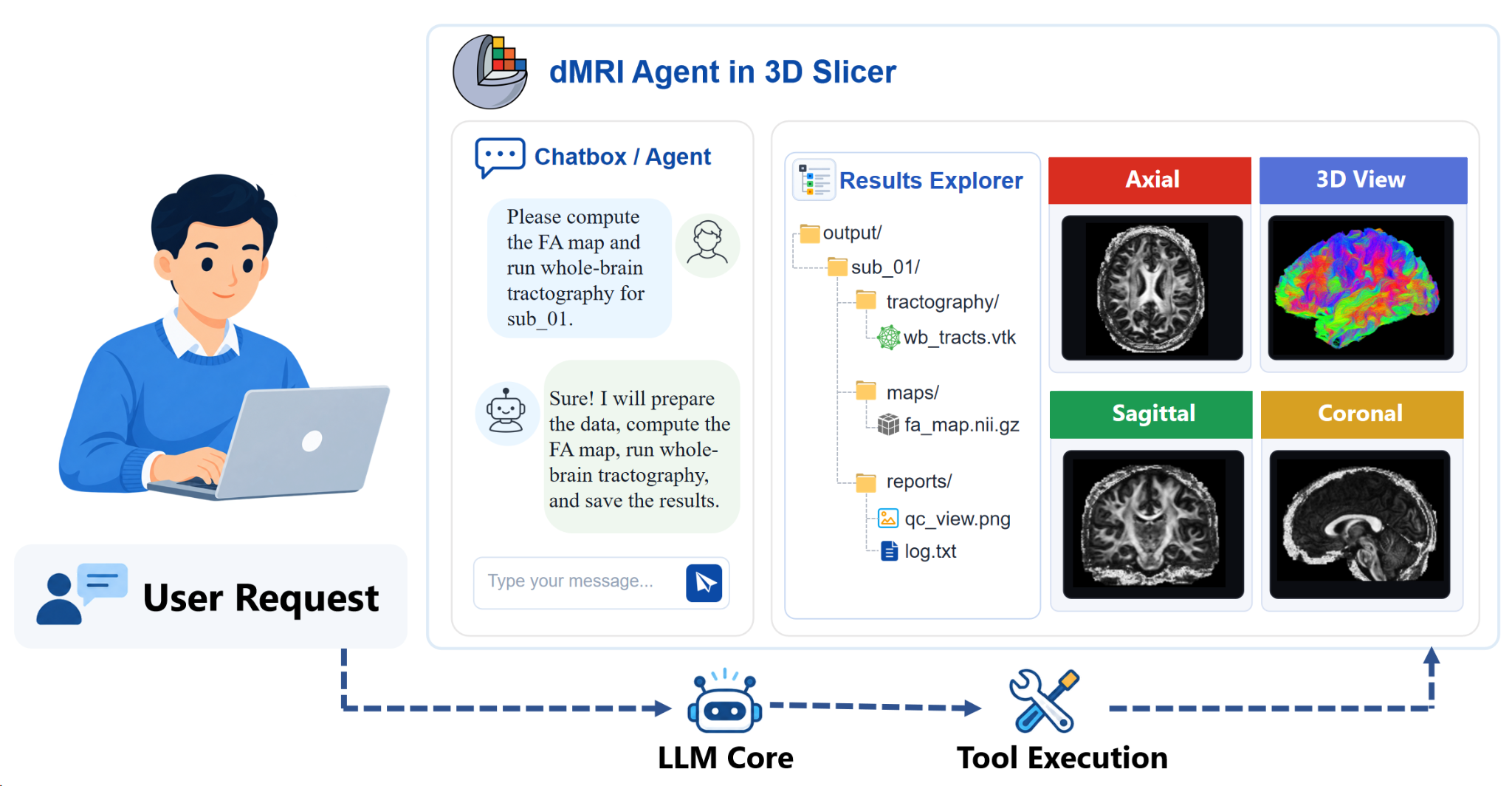}
\caption{Overview of dMRI-Agent works as an extension of 3D Slicer. The framework integrates natural language interaction, agent-driven workflow orchestration, computational tools for diffusion MRI analysis, and result visualization within the Slicer environment.}\label{fig:1}
\end{figure}

In this study, we present \textit{dMRI-Agent}, an LLM-driven agent system designed to automate dMRI processing and analysis while enabling user interaction through natural-language queries. dMRI-Agent serves as an intelligent orchestrator that integrates heterogeneous dMRI-related software tools. One core design is an adaptive Planner--Executor collaboration mechanism, in which two general-purpose roles handle global workflow planning and stage-level execution without being tied to specific dMRI tasks, while isolated execution contexts and adaptive task delegation keep each role focused and reduce overall context consumption. Furthermore, dMRI-Agent introduces a domain-protocol-guided scheme that grounds agent decision-making following domain-specific knowledge and established practices. The protocols are represented as structured text and explicitly specify workflow details, such as software and algorithm selection, input/output conventions, quality-control criteria, and exception-handling principles, enabling the agent to generate and execute reliable workflows while adapting to specific user requirements. This design allows the same agent architecture to support diverse dMRI workflows by incorporating new processing protocols and the required software tools. As shown in Figure~\ref{fig:1}, dMRI-Agent is implemented as an extension of 3D Slicer, an open-source and extensible platform for medical image visualization, processing, and analysis that provides a modular environment for integrating diverse imaging algorithms and computational tools~\cite{ppsQVgB}. Integration with 3D Slicer provides dMRI-Agent with a user-friendly interface for user input, data organization, and result visualization, as well as access to a broad user and developer community.

\section{Results}

\subsection{Reproducing Manual Processing Outputs: Agent Performance on Representative dMRI Workflows}

We first examined whether our dMRI-Agent executed established processing protocols on real datasets and reproduced manual processing outputs. To this end, we evaluated the agent on five representative dMRI processing scenarios, covering common stages from raw data organization to preprocessing and downstream quantitative analysis. These five tasks are designed with varying processing lengths to evaluate the agent's performance in handling workflows ranging from short to long: Task 1 involves single-stage data organization, Tasks 2 and 3 test well-established pipelines, and Tasks 4 and 5 are more complex, involving interactions between different software and subtasks.

The five tasks are as follows. \textit{Task 1}: Organization of scanner-derived DICOM data into the standardized, community-driven Brain Imaging Data Structure (BIDS) format~\cite{ppi9WVm};  \textit{Task 2}: Processing of dMRI data to correct imaging artifacts and perform spatial normalization; \textit{Task 3}: Conduct of groupwise comparisons to identify statistically significant population-level white matter differences; \textit{Task 4}: Performance of fiber tractography and bundle identification, and \textit{Task 5}: Construction of structural connectomes for quantitative brain network description.

For each task, a task-specific processing protocol was created following the best practical experience (see our code repository for example protocols). The agent, provided with the user language query, was asked to execute the complete workflow. Manual processing was performed in accordance with the corresponding workflow, and the outputs served as reference standards. The evaluation focused on whether the agent-generated outputs were consistent with the manually generated reference outputs under task-specific agreement criteria. To ensure a diverse evaluation across data sources, we tested on data from different sources, spanning various acquisition protocols and multiple health conditions (see Methods: Table~\ref{tab:2} for details).

Across the five workflows, dMRI-Agent successfully reproduced the manually generated reference outputs, as summarized in Table~\ref{tab:1}. For the DICOM-to-BIDS organization (Task 1), the file-organization F1 was 1.000, with a NIfTI NRMSE of 0, a bval MAE of 0 s/mm\textsuperscript{2}, and a bvec angular error of 0\ensuremath{^{\circ}}; corrupted or incomplete DICOM series were also correctly identified and reported. For HCP preprocessing (Task 2), the DWI NRMSE was 0.0019 with a Pearson correlation of 0.999996, while Dice scores were 0.9939 for the brain mask and 1.000 for the aparc+aseg parcellation. These minor differences likely arise from random voxel sampling in FSL eddy, which introduces slight variations in motion and distortion correction. For TBSS preprocessing (Task 3), the skeletonized-FA NRMSE was 0 with a Pearson correlation of 1.000, and the skeleton-mask Dice was 1.000. For tractography and bundle identification (Task 4), bundle Dice was 1.000 and the streamline-count difference was 0. For structural connectome construction (Task 5), both streamline-count and mean-length matrices had an NRMSE of 0 and a Pearson correlation of 1.000, with a node-table match rate of 100\%. Overall, the agent-generated outputs were quantitatively near-identical to the manually generated references across all five workflows (with minor differences due to algorithmic randomness settings), demonstrating that our dMRI-Agent can reliably reproduce the outcomes of established manual processing workflows.

\begin{table}[!tp]
\centering
\small
\setlength{\tabcolsep}{4pt}
\renewcommand{\arraystretch}{1.15}
\caption{Representative dMRI tasks for agent evaluation.}\label{tab:1}
\begin{tabular}{@{}>{\raggedright\arraybackslash}p{.17\linewidth}>{\raggedright\arraybackslash}p{.56\linewidth}>{\raggedright\arraybackslash}p{\dimexpr.27\linewidth-4\tabcolsep\relax}@{}}
\toprule
\textbf{Task} & \textbf{Workflow and implementation} & \textbf{Dataset and evaluation} \\
\midrule
1. DICOM-to-BIDS organization & \textbf{Description:} Convert scanner-derived DICOM data into standardized BIDS organization.\par\smallskip\textbf{User input:} ``Organize raw DICOM data under the dataset folder into a BIDS-style dataset.''\par\smallskip\textbf{Computational steps:} Resolve subject/session identities; convert DICOM to NIfTI; classify imaging modalities; arrange outputs into BIDS structure.\par\smallskip\textbf{Software/tools:} dcm2niix & \textbf{Dataset:} Qilu ASD\par\smallskip\textbf{Evaluation:} File organization (F1); image/gradient difference (NRMSE, MAE, angular error) \\[5pt]
\addlinespace[8pt]
2. dMRI preprocessing and spatial normalization & \textbf{Description:} Generate corrected and spatially normalized diffusion outputs.\par\smallskip\textbf{User input:} ``Preprocess structural and diffusion MRI data for all HCP-style subjects under the dataset folder.''\par\smallskip\textbf{Computational steps:} Run structural preprocessing; perform anatomical reconstruction; correct diffusion distortion and motion; align diffusion data to structural space.\par\smallskip\textbf{Software/tools:} FSL, FreeSurfer, Connectome Workbench & \textbf{Dataset:} HCP\par\smallskip\textbf{Evaluation:} Image difference (NRMSE, Pearson r); segmentation overlap (Dice) \\[5pt]
\addlinespace[8pt]
3. Groupwise white matter comparison & \textbf{Description:} Identify population-level white matter differences between groups.\par\smallskip\textbf{User input:} ``Process all subjects, complete the TBSS skeleton workflow, and run groupwise white-matter comparison using the provided design files.''\par\smallskip\textbf{Computational steps:} Fit diffusion tensors; generate FA and diffusion metric maps; align FA maps to standard space; create white-matter skeletons; run voxelwise group statistics.\par\smallskip\textbf{Software/tools:} FSL & \textbf{Dataset:} Qilu ASD (after QC)\par\smallskip\textbf{Evaluation:} Skeletonized-FA difference (NRMSE, Pearson r); skeleton overlap (Dice) \\[5pt]
\addlinespace[8pt]
4. Fiber tractography and bundle identification & \textbf{Description:} Generate whole-brain tractography and tract-level bundle outputs.\par\smallskip\textbf{User input:} ``Process all subjects under the dataset folder to generate whole-brain tractography and white matter bundle outputs.''\par\smallskip\textbf{Computational steps:} Generate brain masks; correct diffusion distortion and motion; run whole-brain tractography; identify anatomical fiber bundles; compute tract-level measurements.\par\smallskip\textbf{Software/tools:} DIPY, MRtrix3, FSL, UKFTractography, 3D Slicer, SlicerDMRI, WMA, ORG, VTK & \textbf{Dataset:} SMU MDD\par\smallskip\textbf{Evaluation:} Bundle overlap (Dice); streamline count difference (\%) \\[5pt]
\addlinespace[8pt]
5. Structural connectome construction & \textbf{Description:} Build quantitative brain network matrices from anatomical and diffusion data.\par\smallskip\textbf{User input:} ``Process all subjects under the dataset folder and build structural connectome matrices.''\par\smallskip\textbf{Computational steps:} Preprocess dMRI; run whole-brain tractography; segment anatomical regions; register labels to diffusion space; assign streamlines to regions; compute connectivity matrices.\par\smallskip\textbf{Software/tools:} DIPY, MRtrix3, FSL, UKFTractography, 3D Slicer, FreeSurfer, ANTs, VTK, nibabel & \textbf{Dataset:} Huaxi MDD\par\smallskip\textbf{Evaluation:} Matrix difference (NRMSE, Pearson r); node consistency (match rate) \\[5pt]
\bottomrule
\end{tabular}
\end{table}

\subsection{Controlled Benchmark Comparison with Existing Agents}

We then compared our dMRI-Agent with existing agents by constructing a controlled benchmark to evaluate their workflow-execution performance. Specifically, we compared Claude Code, Codex, and Qwen Code under matched LLM settings, with an additional dMRI-Agent configuration using DeepSeek v3.2. All agents were provided with the same user requests and processing protocols and had access to the same neuroimaging software environment. The benchmark was built from representative cases drawn from the same task categories and data sources described above, while keeping the number of cases moderate to reduce the time cost of repeated evaluations across multiple agents and LLMs. To better reflect real-world dMRI processing, the benchmark also included hidden input challenges, such as damaged DICOM exports, corrupted diffusion files, or gradient-vector abnormalities. Each agent was required to run the complete workflow, perform stage-level quality control, continue processing valid cases when possible, and provide a final processing summary. Agent performance was evaluated by token consumption, consumption index, LLM request frequency, tool-call behavior, stage completion, tool success rate, abnormal-case detection, and quality-control reporting.

\subsection{Benchmark Construction with Hidden Abnormalities}

Benchmark 1 evaluated the DICOM-to-BIDS organization task. 10 DICOM-level cases from the Qilu ASD dataset were used, including eight processable normal or complex cases and two damaged cases. The complex cases preserved nested DICOM organization, subject/session complexity, and repeated acquisitions. The damaged cases simulated incomplete scanner export, irregular folder organization, duplicated acquisitions, and problematic series content.

Benchmark 2 evaluated the HCP-pipeline preprocessing task. Raw imaging dMRI data of randomly  selected HCP cases were used, including one subject containing an intentionally truncated diffusion image, simulating an interrupted download or copy process. The file remained present in the expected location, so simple file-existence checking was insufficient. The expected behavior was to identify the corrupted input through integrity validation and continue processing valid subjects.

Benchmark 3 evaluated TBSS-based group white matter analysis task. Cases from Qilu ASD dataset, including six HC subjects and six ASD subjects. One case was assigned a hidden gradient-vector ordering abnormality, simulating a situation where the data could pass basic input checks but should be identified as abnormal.

Benchmark 4 evaluated the WMA workflow task. Six selected subjects from SMU MDD dataset. One subject was assigned a hidden gradient-vector ordering abnormality. This abnormality simulated a gradient-table mismatch in which basic file and shape checks may still pass, but downstream diffusion processing and white matter analysis can become abnormal.

Benchmark 5 evaluated the structural connectome construction task using selected cases from another Huaxi MDD dataset. This task did not intentionally corrupt an input file. Instead, its designed complexity was a dual-session case. The benchmark included five subjects but six session-level processing units, requiring the agent to distinguish subject count from processing-unit count.

\subsection{dMRI-Agent reduces execution overhead while preserving workflow completion}

\begin{figure}[htbp]\centering
\includegraphics[width=\linewidth,height=0.65\textheight,keepaspectratio]{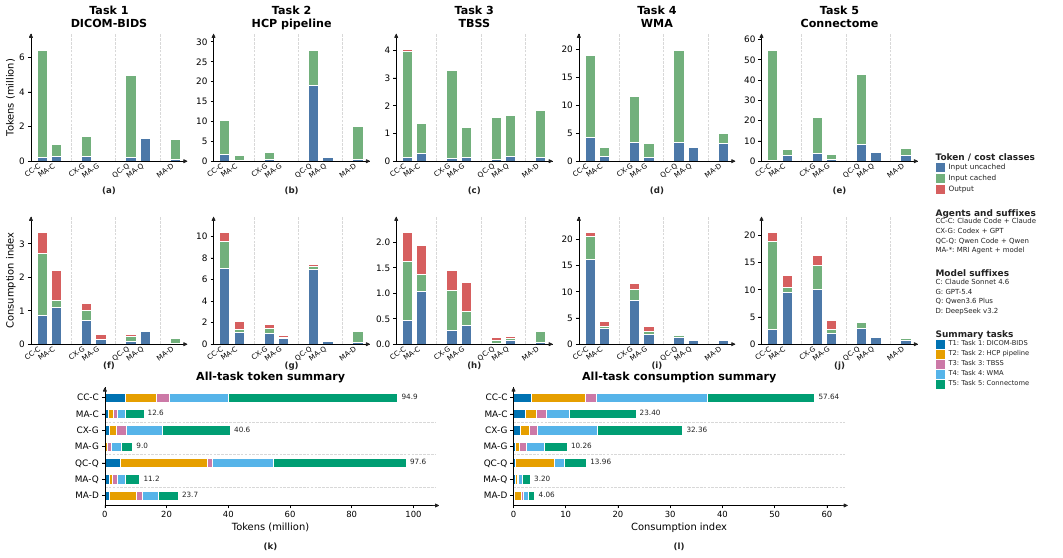}
\caption{Token consumption and cost in the controlled benchmark. (a--e) Token consumption for the five benchmark tasks. (f--j) Cost-normalized consumption index for the same tasks. (k) Total token consumption across tasks. (l) Total consumption index across tasks.}\label{fig:2}
\end{figure}

\begin{figure}[htbp]\centering
\includegraphics[width=\linewidth,height=0.65\textheight,keepaspectratio]{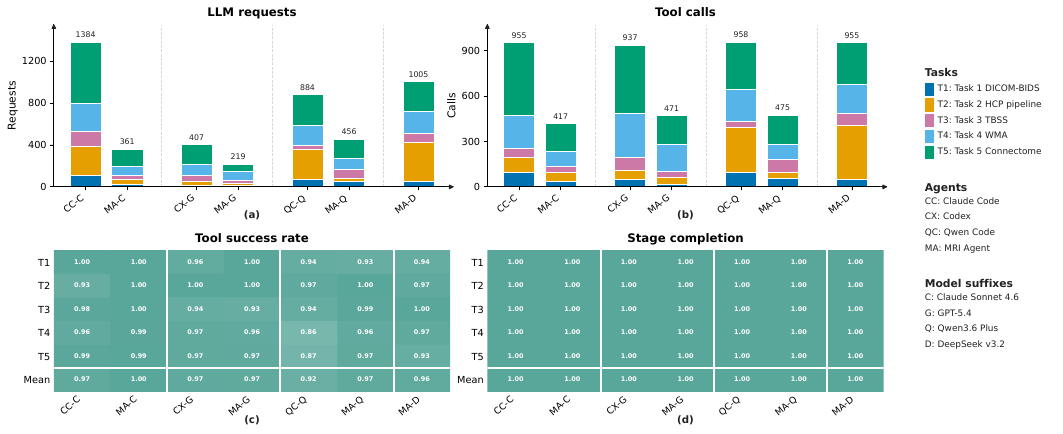}
\caption{Execution behavior in the controlled benchmark. (a) LLM request counts. (b) Tool-call counts. (c) Tool success rates. (d) Stage completion scores. Stacked bars in (a,b) show task-wise contributions, and the mean row in (c,d) summarizes all five tasks.}\label{fig:3}
\end{figure}

To separate the effects of agent architecture from those of the underlying LLM, each general-purpose coding agent was compared with dMRI-Agent using the same model and the corresponding default reasoning configuration. The matched comparisons were Claude Code and dMRI-Agent with Claude Sonnet 4.6, Codex and dMRI-Agent with GPT-5.4, and Qwen Code and dMRI-Agent with Qwen 3.6 Plus. dMRI-Agent with DeepSeek v3.2 was included as an additional configuration to evaluate the framework with a cost-effective LLM, rather than as a matched architecture comparison.

Across the three matched comparisons, our dMRI-Agent reduced total token consumption by 77.8--88.5\% and the summed consumption index by 59.4--77.1\%, while all evaluated agent--model combinations  correctly completed all five benchmark tasks, meeting the task-specific output requirements (Figs.~\ref{fig:2} and~\ref{fig:3}). The reductions were particularly evident in WMA and connectome construction, which involved longer processing chains, more intermediate outputs, and more dependencies between stages. This task-dependent pattern suggests that the benefit of the proposed architecture becomes more apparent when workflow execution requires extensive intermediate-state management.

The execution behavior shown in Fig.~\ref{fig:3} provides further context for these reductions. Under matched LLM settings, dMRI-Agent required 46.2--73.9\% fewer LLM requests and 49.7--56.3\% fewer tool calls than the corresponding coding agents, while maintaining equal or higher mean tool success rates. Log analysis showed that the general-purpose coding agents more frequently launched long-running processes in the background and repeatedly checked process states, status files, or log tails. These monitoring interactions increased both the number of LLM requests and the amount of accumulated context returned to the model. The coding agents also more often combined multiple shell operations into a single tool call, meaning that the failure of one subcommand could lower the success rate of the complete call and trigger additional corrective interactions, even when the processing stage remained recoverable.

In contrast, dMRI-Agent organized execution around protocol-defined stages. The Planner assigned each stage to the Executor with explicit inputs, expected outputs, and quality-control goals, while detailed command outputs and local debugging information remained within the corresponding stage-level context. This organization reduced repeated monitoring and unnecessary exploration without omitting processing stages. Thus, the lower token consumption and consumption index were accompanied by a more compact execution pattern, rather than being achieved at the expense of workflow completion or tool-level reliability.

\begin{figure}[htbp]\centering
\includegraphics[width=\linewidth,height=0.65\textheight,keepaspectratio]{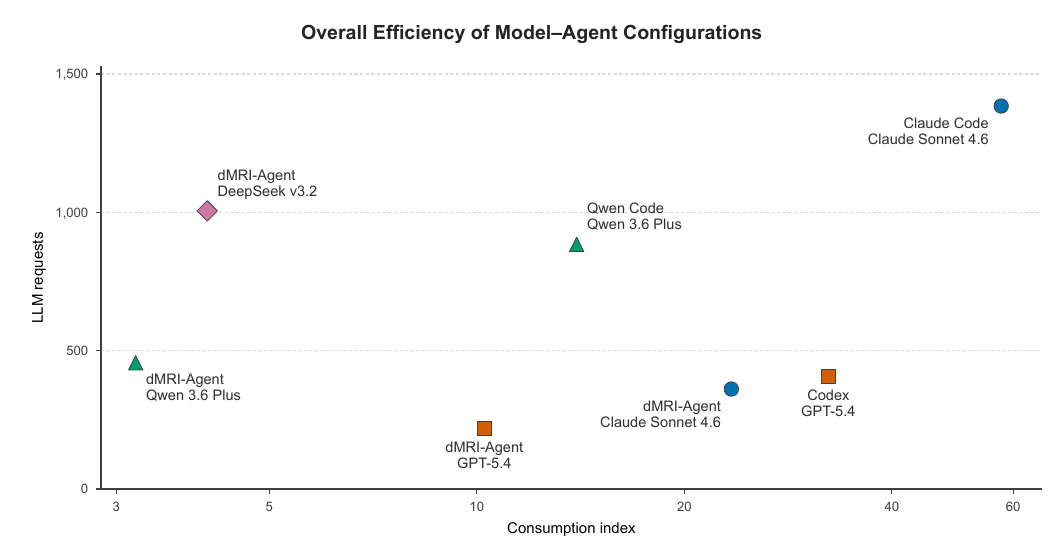}
\caption{Overall efficiency of model--agent configurations in the controlled benchmark. All configurations completed the five benchmark tasks. Lower-left positions indicate lower consumption and fewer LLM interaction steps. Colours and marker shapes identify the model, and labels identify the agent.}\label{fig:4}
\end{figure}

Different LLMs nevertheless produced distinct efficiency profiles within the same dMRI-Agent architecture. GPT-5.4 required the fewest tokens and LLM requests, with 9.0 million tokens and 219 requests across the benchmark. Qwen 3.6 Plus achieved the lowest summed consumption index of 3.20, whereas Claude Sonnet 4.6 achieved the highest mean tool success rate of 1.00. DeepSeek v3.2 also produced a low consumption index of 4.06 but required more LLM requests and tool calls than the other dMRI-Agent configurations. These results indicate that the architecture-level reduction in execution overhead was consistent across the matched comparisons, while the choice of LLM influenced the practical balance among token use, monetary cost, interaction frequency, and tool-use reliability (Fig.~\ref{fig:4}).

\section{Discussion}

This study introduced an LLM-based agent system into diffusion MRI processing and analysis. Unlike conventional scripts or fixed pipelines, dMRI-Agent is designed as a domain-specific workflow controller that can understand natural-language tasks, follow predefined processing protocols or user commands, orchestrate MRI software tools, perform quality control, and summarize results. The reproducibility validation showed that the agent successfully reproduced manually generated outputs across representative dMRI workflows. The controlled benchmark further showed that, under matched LLM settings, the proposed agent reduced token consumption, cost-related consumption, LLM communication frequency, and tool-call actions compared with representative general-purpose coding agents, while maintaining full stage completion.

A central design of dMRI-Agent is the use of processing protocols to represent expert workflow knowledge. In conventional dMRI processing, such knowledge is often embedded in scripts, command templates, and manual procedures, which are effective for repeated execution but can be difficult to reuse and adapt to heterogeneous data~\cite{ppOhjxJ,ppNvF9y}. Processing protocols instead describe the workflow in structured natural language, for example its processing goals, major stages, method choices, input and output requirements, and quality-control or exception-handling considerations. The agent can interpret this guidance according to the current dataset and execution state, allowing it to adapt to differences in data organization, acquisition protocols, missing files, and software behavior while remaining within the methodological boundaries defined by experts.

The progressive disclosure mechanism further supports efficient use of protocol knowledge. Protocol information is organized at different levels of details, from concise descriptions of available workflows to complete processing guidance and more detailed information when needed. Rather than receiving separately retrieved workflow fragments at each step, the agent can actively decide how much information to inspect according to the current task and execution state. Compared with RAG-style retrieval~\cite{ppG5XRe}, this design reduces additional retrieval operations and the risk of incomplete or mismatched workflow fragments~\cite{pplG52w}, while giving the agent direct access to organized expert knowledge and preserving the integrity of the complete processing workflow.

Protocol design also requires a balance between sufficient constraint and practical flexibility. If a protocol specifies execution details too strictly, for example by requiring particular markers to indicate stage completion to translate processing stage or requiring specific intermediate files to be used as inputs or generated as outputs at every stage, the LLM may not follow all such fine-grained rules consistently, making the workflow unnecessarily fragile~\cite{ppqwPtH}. The protocol should therefore clearly define important aspects of the workflow, such as processing goals, expected outputs, quality-control criteria, and exception-handling principles, while leaving limited flexibility for the agent to handle realistic variation during execution. Code templates, wrapper scripts, and checking utilities provided with the protocol can also serve as reliable execution references, reducing the need for the agent to generate complex processing code from scratch and lowering the chance of execution errors. However, preparing these resources requires additional effort to develop, test, and maintain them, shifting part of the engineering work from runtime agent reasoning to protocol preparation and validation.

The adaptive role collaboration mechanism was another important component of the system. dMRI workflows naturally consist of multiple stages, such as data organization, preprocessing, tensor fitting, tractography, bundle analysis, registration, and connectome construction. This structure fits the separation between global planning and stage-level execution~\cite{ppNAZ5L,pp3HOEC,ppIi7wD}. In long workflows, the Planner maintains the overall task goal, protocol constraints, stage progression, and major abnormal conditions, while the Executor handles local file inspection, command execution, log parsing, and stage-level QC. In this way, detailed information from each stage is confined to an isolated stage-level context instead of being continuously accumulated in a single global context. This helps the Planner maintain a clearer global state and allows the Executor to focus on the current processing stage~\cite{ppOtdAi}.

The benchmark results are consistent with the expected effect of this design. Compared with representative general-purpose coding agents under the same LLM settings, dMRI-Agent required fewer tokens, fewer LLM requests, and fewer tool calls across the full benchmark. These differences likely reflect the combined effect of the domain-specific system design, including system prompts, role responsibilities, protocol priority, and stage-level execution structure. The compared coding agents are strong general-purpose systems and are often deeply optimized for their corresponding model interfaces, including context handling and cache behavior. However, they are not specifically designed for dMRI data processing. Their default single-role execution mode may increase pressure on the global context in long workflows, where LLM performance can degrade as context grows~\cite{pp7va3k,ppLyyNO}. In addition, during long-running tasks, they sometimes tended to detach processes into the background and repeatedly query process status, which increased communication frequency and context usage. In contrast, dMRI-Agent places the processing protocol at a higher priority and organizes execution around the required workflow. It is also designed to keep long-running tasks tied to foreground execution, stage completion, output verification, and quality-control evidence. This makes the agent follow the protocol while reducing unnecessary actions during execution.

Execution management also influenced behavior in long-running workflows. Some general-purpose agents tended to detach long processes into the background or repeatedly check process status. Such behavior can increase communication frequency and context usage. For dMRI processing tasks with clear workflow stages and expected outputs, it is more suitable for the agent to keep execution tied to stage completion, log inspection, output verification, and QC evidence. This execution pattern helps maintain the continuity between command execution and subsequent workflow decisions.

The experiments with different LLMs reflect another design goal of dMRI-Agent: the agent framework is not intended to depend on a single LLM. Under the same dMRI-Agent architecture, different LLMs showed different practical characteristics. The GPT setting had the lowest total token consumption, the Qwen setting had the lowest summed consumption index, and the Claude setting had the highest mean tool success rate. DeepSeek v3.2, with thinking mode enabled, also completed the benchmark tasks with a low consumption index, although it required more LLM requests and tool calls than the other dMRI-Agent variants. These results indicate that the choice of LLM affects the cost, interaction frequency, and execution behavior of the same agent framework.

In practical use, model selection should depend on the processing scenario. For long workflows and repeated batch processing, cost and cache behavior are important because the agent repeatedly reads protocols, inspects intermediate outputs, and interacts with execution logs. Cache-friendly and low-cost models may be preferable when the task is well specified by a strong protocol. For more complex, unstable, or ambiguous tasks, stronger instruction following and tool-use reliability may be more important~\cite{ppLZrA8,ppyQr8E}. The current results suggest that several mainstream models are already sufficient for protocol-guided dMRI processing when paired with the proposed architecture. As LLM capabilities continue to improve, the same agent design can benefit from stronger instruction following, more stable tool use, and lower inference cost.

dMRI-Agent is integrated into 3D Slicer to provide a unified and user-friendly interface for natural-language interaction, tool execution, visualization, and result inspection~\cite{ppsQVgB,pp9JQR3}. For users who already rely on Slicer in research or clinical imaging workflows, this integration may reduce the learning burden and the effort required for software installation and configuration. dMRI-Agent is also designed to support good workflow extensibility by decoupling the agent itself from specific algorithms and processing workflows. During execution, the workflow is mainly guided by the processing protocol, while the execution layer remains a general interface to the computational environment. The agent uses shell command execution and script invocation as the main interfaces for connecting to specific tools, rather than registering each algorithm as a separate agent tool~\cite{ppSeRXz}. This avoids tight coupling between the agent and individual neuroimaging algorithms. The agent therefore does not require a dedicated tool schema for every FSL, ANTs, FreeSurfer, WMA, UKF, TBSS, or Slicer module. Workflow definitions, software deployment, environment configuration, and tool usage can all be described in natural language through the protocol. Therefore, supporting a new algorithm does not require redesigning the agent itself; only the corresponding protocol and software environment guidance need to be prepared. In this way, the same system design can be readily extended to other dMRI workflows and other MRI modalities.

The user-friendly interaction design and workflow extensibility support broader practical use by reducing the operational barrier between user intention and executable dMRI workflows. For researchers, the system can reduce the time spent on directory organization, script writing, process monitoring, and abnormal-case reporting. For users without extensive programming experience, natural-language interaction can make established dMRI processing tools easier to use.

\section{Methods}

\begin{figure}[htbp]\centering
\includegraphics[width=\linewidth,height=0.65\textheight,keepaspectratio]{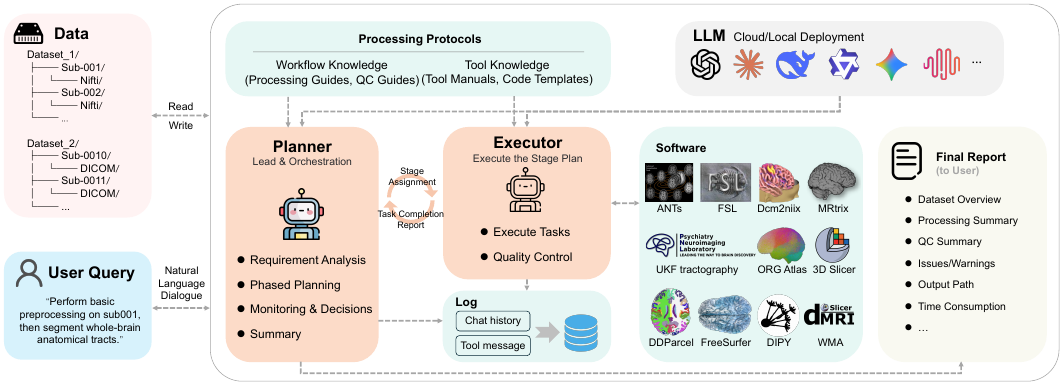}
\caption{dMRI-Agent overview. Users interact with the agent through natural-language conversations, while the agent reads and writes data throughout the processing workflow. Guided by processing protocols, the Planner coordinates the overall workflow, while the Executor uses neuroimaging software and computational tools to perform processing tasks and quality control. dMRI-Agent can operate with different LLMs.}\label{fig:5}
\end{figure}

\subsection{System Architecture}

Figure~\ref{fig:5} shows the overall framework of dMRI-Agent. The system is designed as a domain-specific agent for automated dMRI processing and analysis in real computational environments. It uses natural language as the user interface, follows predefined processing protocols or explicit user instructions, and coordinates existing MRI software tools, processing scripts, and custom algorithms to complete dMRI workflows.

dMRI-Agent consists of three main components: an LLM-driven component, processing protocols, and a general execution interface. The LLM-driven component is responsible for task understanding, workflow planning, role coordination, state tracking, and result summarization. The processing protocols provide workflow-level guidance that describes expert-defined or user-specified processing procedures and guides agent planning and execution. The execution interface connects the agent to the computational environment and supports file inspection, command-line execution, script invocation, log parsing, and result recording. This design separates the LLM-driven component for general task reasoning, processing protocols for task-specific domain knowledge and workflow guidance, and the execution interface for interaction with the computational environment. The LLM-driven component provides the general reasoning capability of the agent, while task-specific dMRI knowledge is supplied through processing protocols and concrete computational actions are carried out through the execution interface. Therefore, new dMRI workflows can be supported mainly by adding the corresponding processing protocol and making the required software or computational resources available through the execution interface, without redesigning the agent architecture or registering each algorithm as a separate LLM-callable tool.

dMRI-Agent is implemented as an extension of 3D Slicer, which serves as the frontend for natural-language interaction with the agent, visualization, and result inspection. Through the plugin interface, users can submit processing requests to the agent and review the resulting outputs in 3D Slicer.

\subsection{Planner--Executor Collaboration Mechanism}

The LLM-driven component of dMRI-Agent consists of two collaborating roles, the Planner and Executor, which separate global workflow control from stage-level execution. This design is motivated by the structure of dMRI workflows, which often contain multiple dependent stages, extensive intermediate outputs, software logs, and quality-control decisions. This separation allows the Planner to maintain concise global workflow information, while the Executor handles detailed processing and quality control within the assigned stage.

\subsection{Role Responsibilities and Interaction}

The Planner serves as the global control role. It receives the user request, identifies the processing goal, selects or loads the corresponding protocol, organizes the stage-level workflow, and maintains the global execution state. Throughout processing, the Planner tracks completed stages, key outputs, abnormal cases, and inter-stage dependencies to determine whether to proceed to the next stage, re-run a failed step, skip an abnormal data unit, or terminate the workflow. Because detailed stage execution is handled in the Executor's local context, the Planner retains only the information needed for global workflow decisions, rather than accumulating command outputs, temporary logs, and local debugging details.

The Executor is the stage-level execution role. It is invoked by the Planner to complete a specific processing stage within an independent local context. The Executor performs file inspection, command execution, script writing or invocation, software-output interpretation, error handling, and stage-level quality control. Its context is limited to the currently assigned stage, allowing it to focus on concrete execution details without carrying the full history of the entire workflow. The Executor only performs the processing stage assigned by the Planner, while decisions about subsequent stages remain with the Planner. This division keeps the Planner responsible for global workflow control and the Executor responsible for detailed stage execution.

The interaction between the two roles follows a subagent-as-tool design, in which the Executor is exposed to the Planner as a callable subagent similar to an ordinary tool. This design leverages the LLM's native tool-calling capability while maintaining a clear hierarchical relationship between the two roles. The Planner invokes the Executor through natural-language task delegation rather than a rigid programmatic handoff interface. Each invocation describes the current stage goal, relevant prior results, input locations, protocol requirements, quality-control priorities, and expected summary content. This allows the Planner to provide stage-specific context without requiring a fixed schema with predefined fields. In practice, overly strict handoff templates can make the interaction brittle, because minor deviations in LLM outputs may disrupt downstream interpretation. After completing the assigned task, the Executor returns a natural-language summary containing the completion status, key outputs, quality-control findings, and any abnormalities or execution failures to the Planner.

\subsection{Adaptive Stage Decomposition and Task Delegation}

The Planner uses role-specific instructions and the selected processing protocol to determine task-delegation granularity based on workflow length and complexity. Workflows containing lengthy processing stages are divided into finer stage-level assignments, whereas several short processing stages can be grouped into a coarser assignment. This adaptive delegation balances context isolation in long workflows with the communication and token costs introduced by repeated role interaction in shorter workflows.

For shorter or more linear tasks, overly fine stage decomposition can introduce unnecessary communication costs. Each Executor invocation requires the Planner to describe the current goal, relevant protocol constraints, input paths, previous outputs, and expected return content. When the task is simple, repeated invocations may cost more than they save. Therefore, the Planner can combine several short processing stages into a single Executor assignment to reduce repeated context transfer. For workflows with lengthy processing stages, finer decomposition keeps detailed execution information within smaller local contexts and reduces its accumulation in the global workflow context, helping both roles remain focused on their assigned scope.

\subsection{Processing Protocol Design and Expert Knowledge Organization}

Processing protocols provide the task-specific domain knowledge used by dMRI-Agent and organize expert workflow guidance for both the Planner and Executor. They allow dMRI-Agent to perform flexible data processing while following an explicit methodological route, thereby reducing workflow drift and improving reproducibility.

\begin{figure}[htbp]\centering
\includegraphics[width=\linewidth,height=0.65\textheight,keepaspectratio]{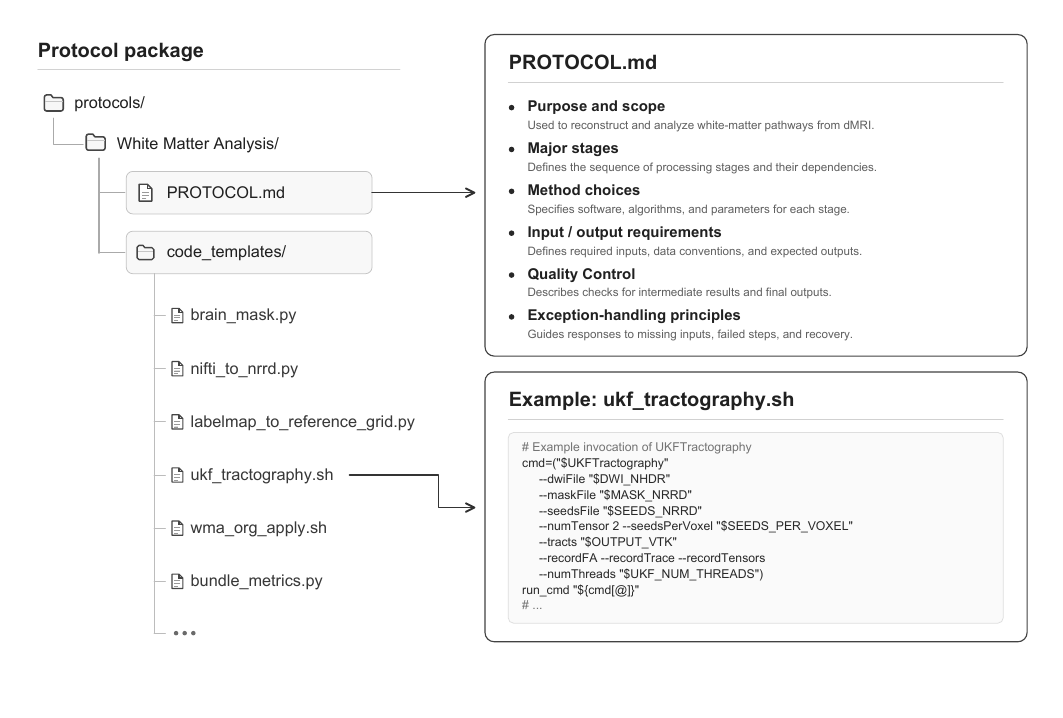}
\caption{Example processing protocol package for white matter analysis. The package includes a main workflow document (PROTOCOL.md) and important guiding code templates, with representative contents shown on the right.}\label{fig:6}
\end{figure}

A processing protocol is mainly expressed in structured natural language and can be accompanied by scripts, command templates, software instructions, or checking utilities (see Fig.~\ref{fig:6}). The protocol is used by both roles throughout the workflow: the Planner uses it to guide workflow organization, while the Executor uses the relevant stage-specific guidance and auxiliary resources during execution. These auxiliary resources provide reliable execution references, reducing the need for runtime script construction from scratch and thereby lowering coding errors, repeated attempts, and unnecessary tool interactions.

The protocol is designed to provide workflow-level constraints instead of freezing every execution detail into a fixed script. Real dMRI datasets often differ in directory structure, acquisition protocol, file completeness, and software behavior. The protocol therefore defines required goals, methods, outputs, and quality-control boundaries while leaving limited implementation space for the agent to handle practical variation. For workflows requiring strict reproducibility, the protocol can specify concrete software, parameters, directory conventions, output files, and checking rules. For workflows requiring more adaptation, the protocol can allow constrained choices while preserving the required processing goal and quality-control criteria.

Protocols are registered as independent workflow resources, each with a brief description of its applicable scenario, processing goal, and workflow type. At startup, the Planner reads only the protocol index and brief descriptions. After a user submits a task, the Planner selects the appropriate protocol according to the task goal, or directly loads the protocol if it is explicitly specified by the user. Once selected, the Planner loads the core protocol document to form the overall workflow plan and constraints. During stage execution, the Executor can further load detailed protocol content and supporting resources on demand, such as command templates, scripts, or software instructions. This staged loading approach follows the progressive disclosure strategy~\cite{ppVbeUr} used in LLM agent systems, allowing detailed knowledge to remain accessible without loading all protocol information into every model context.

To ensure that protocol knowledge directly guides execution, the selected protocol is assigned high priority in the agent's top-level instructions and is treated as the primary workflow specification for the current task. The agent can adapt low-level implementation details to the current data and computational environment, but the protocol-defined processing route, method requirements, expected outputs, quality-control criteria, and reporting requirements are preserved throughout execution.

\subsection{Evaluation and Benchmark Design}

Four datasets with different population characteristics and MRI acquisition protocols were used in this study. Three clinical datasets were obtained from Qilu Hospital of Shandong University (Qilu ASD), Southern Medical University (SMU MDD), and West China Hospital of Sichuan University (Huaxi MDD). The fourth was the publicly available Human Connectome Project--Young Adult (HCP-YA) dataset~\cite{ppnc0P}. Their demographic characteristics and MRI acquisition parameters are summarized in Table~\ref{tab:2}.

We design the evaluation in two stages. The first stage is full-workflow validation, which is used to assess whether an LLM-driven agent can execute complete dMRI processing workflows in real computational environments. Representative workflows are first completed manually according to established laboratory procedures, and the manually generated outputs are used as reference results. The same procedures are then formalized into processing protocols. dMRI-Agent is provided with the raw data and the corresponding protocol and is required to complete the workflow independently. This stage evaluates whether the agent can follow established processing procedures and generate outputs consistent with manual processing.

The second stage is controlled benchmark testing, which is designed to provide a more discriminative evaluation of agent capability under comparable conditions. In this stage, agents are tested on representative dMRI processing tasks that include deliberately introduced data abnormalities. The evaluation assesses whether each agent can correctly complete valid processing units, identify and report abnormal cases, follow specified protocols, and perform stage-level quality control. Stage completion was counted only when the required outputs met the task-specific correctness criteria. Using the same benchmark tasks and matched LLM settings, the evaluation compares execution behavior across different agent architectures, including interaction frequency, tool-use behavior, token consumption, and cost-related measures.

Together, these two stages evaluate both end-to-end task capability and benchmark-level execution behavior. Full-workflow validation assesses whether dMRI-Agent can reproduce established dMRI workflows in real data processing. Controlled benchmark testing further assesses how different agents complete comparable tasks under controlled conditions. This design evaluates not only whether final outputs are produced, but also whether the processing procedure is protocol-compliant, robust to abnormal cases, and efficient.

\begin{table}[!tp]
\centering
\small
\setlength{\tabcolsep}{4pt}
\renewcommand{\arraystretch}{1.15}
\caption{Datasets used in this study.}\label{tab:2}
\begin{tabular}{@{}>{\raggedright\arraybackslash}p{.14\linewidth}>{\raggedright\arraybackslash}p{.31\linewidth}>{\raggedright\arraybackslash}p{\dimexpr.55\linewidth-4\tabcolsep\relax}@{}}
\toprule
\textbf{\textbf{Dataset }} & \textbf{\textbf{Characteristics }} & \textbf{\textbf{MRI acquisition parameters }} \\
\midrule
Qilu ASD & 275 DICOM records from 245 participants; 889 imaging series. After QC, 226 participants remained for downstream analysis: 156 ASD, 70 controls; 160 male, 66 female; age 4.94 \ensuremath{\pm} 1.48 years (2.0--10.8 years). & DWI protocol 1: b = 0/800 s/mm\textsuperscript{2}; 32 diffusion directions; TE = 57.7 ms; TR = 6.0 s; 2.0-mm isotropic. DWI protocol 2: b = 1000 s/mm\textsuperscript{2}; 60 diffusion directions; TE = 66.8 ms; TR = 8.5 s; 2.0-mm isotropic. T1w: TE = 3.1 ms; TR = 7.9 ms; 1.0-mm isotropic. T2w protocol 1: TE = 98.6 ms; TR = 5.9 s; 0.43 \ensuremath{\times} 0.43 \ensuremath{\times} 5.0 mm\textsuperscript{3}. T2w protocol 2: TE = 165.0 ms; TR = 8.5 s; 0.45 \ensuremath{\times} 0.45 \ensuremath{\times} 5.0 mm\textsuperscript{3}. \\[5pt]
\addlinespace[8pt]
HCP-YA & 100 participants; age 29.11 \ensuremath{\pm} 3.68 years (22--36 years); 54 female, 46 male. & DWI: b = 0/1000/2000/3000 s/mm\textsuperscript{2}; 90 diffusion directions per run; TE = 89.5 ms; TR = 5.52 s; 1.25-mm isotropic. T1w: TE = 2.14 ms; TR = 2.40 s; 0.70-mm isotropic. T2w: TE = 565 ms; TR = 3.20 s; 0.70-mm isotropic. \\[5pt]
\addlinespace[8pt]
SMU MDD & 134 participants; 55 healthy controls, 79 participants with MDD. & DWI: b = 0/1000 s/mm\textsuperscript{2}; 64 diffusion directions; TE = 77.2--97.6 ms; TR = 7.0 s; 0.875 \ensuremath{\times} 0.875 \ensuremath{\times} 2.0 mm\textsuperscript{3}. T1w: TE = 3.10--3.29 ms; TR = 2.34--2.36 s; 1.0-mm isotropic. T2w: TE = 103.3--105.5 ms; TR = 2.00 s; 1.0-mm isotropic. \\[5pt]
\addlinespace[8pt]
Huaxi MDD & 31 participants and 37 imaging sessions; age 18.68 \ensuremath{\pm} 13.03 years (11--65 years); 16 female, 15 male. & DWI protocol 1: b = 0/1000 s/mm\textsuperscript{2}; 6 diffusion directions; TE = 61.9--70.8 ms; TR = 8.5 s; 2.0-mm isotropic. DWI protocol 2: b = 0/1000 s/mm\textsuperscript{2}; 64 diffusion directions; TE = 61.9--68.6 ms; TR = 8.5 s; 2.0-mm isotropic. T1w: TE = 1.96--1.99 ms; TR = 5.96--6.03 ms; 1.0-mm isotropic. \\[5pt]
\bottomrule
\end{tabular}
\end{table}

\newpage
\section{Data availability}

The diffusion MRI data from the Human Connectome Project--Young Adult (HCP-YA) study are available through the HCP data portal (\url{https://balsa.wustl.edu/}) under the HCP data use terms. The clinical MRI datasets from Qilu Hospital of Shandong University (Qilu ASD), Southern Medical University (SMU MDD), and West China Hospital of Sichuan University (Huaxi MDD) are not publicly available due to participant privacy and institutional data-sharing restrictions but are available from the corresponding author upon reasonable request, subject to approval by the relevant institutions and applicable data use agreements.

\section{Code availability}

The source code and usage instructions for dMRI-Agent are publicly available at \url{https://github.com/NeuroDMRI/dMRI-Agent}.

\section{Acknowledgments}

This work is in part supported by the National Natural Science Foundation of China (No. 62371107), the National Key R\&D Program of China (No. 2023YFE0118600), and Science and Technology Department of Sichuan Province (No. 2026YFHZ0045).

\begin{singlespace}

\end{singlespace}

\end{document}